\RequirePackage{fix-cm}
\documentclass{article}

\usepackage[T1]{fontenc}
\usepackage{microtype}
\usepackage{graphicx}
\usepackage{subcaption}
\usepackage{booktabs} 
\usepackage{array}
\usepackage{tabularx}
\usepackage{multirow}
\usepackage{float}
\usepackage[table]{xcolor}

\newcolumntype{L}{>{\raggedright\arraybackslash}X}
\newcolumntype{R}{>{\raggedleft\arraybackslash}X}
\newcolumntype{C}{>{\centering\arraybackslash}X}
\newcolumntype{S}{>{\hsize=1.24\hsize\raggedleft\arraybackslash}X}
\newcolumntype{T}{>{\hsize=0.76\hsize\raggedleft\arraybackslash}X}

\usepackage{hyperref}

\usepackage[preprint]{icml2027}

\usepackage{amsmath}
\usepackage{amssymb}
\usepackage{mathtools}
\usepackage{amsthm}

\usepackage[capitalize,noabbrev]{cleveref}

\usepackage[textsize=tiny]{todonotes}

\definecolor{ocyroerow}{HTML}{EEF5FC}
\newcommand{\method}{Ocyroe}

\icmltitlerunning{Ocyroe: Learning and Verifying Draft Trees for Long-Horizon Speculative Decoding}

\begin{document}

\twocolumn[
  \icmltitle{Ocyroe: Learning and Verifying Draft Trees\texorpdfstring{\\}{ }for Long-Horizon Speculative Decoding}



  \icmlsetsymbol{equal}{*}

  \begin{icmlauthorlist}
    \icmlauthor{Hui Zeng}{xd,zgca}
    \icmlauthor{Xinran Wei}{zgca,zgci}
    \icmlauthor{Wenxuan Hou}{xd}
    \icmlauthor{Zixiang Wei}{xd}
    \icmlauthor{Xuwen Xiang}{fudan,zgca}
    \icmlauthor{Hui Li}{xd}
    \icmlauthor{Tianyang Zheng}{xd}
    \icmlauthor{Fusong Ju}{zgca}
    \icmlauthor{Huanhuan Xia}{zgci}
    \icmlauthor{Pengfei Yang}{xd,54}
  \end{icmlauthorlist}

  \icmlaffiliation{xd}{Xidian University, Xi'an, China}
  \icmlaffiliation{zgca}{Zhongguancun Academy, Beijing, China}
  \icmlaffiliation{zgci}{Zhongguancun Institute of Artificial Intelligence, Beijing, China}
  \icmlaffiliation{fudan}{Fudan University, Shanghai, China}
  \icmlaffiliation{54}{National Key Laboratory of Advanced Communication Networks, Shijiazhuang, China}

  \icmlcorrespondingauthor{Xinran Wei}{weixinran@zgci.ac.cn}
  \icmlcorrespondingauthor{Pengfei Yang}{pfyang@xidian.edu.cn}

  \icmlkeywords{speculative decoding, draft trees, tree verification, long-context LLM inference, LLM serving}

  \vskip 0.3in
]



\printAffiliationsAndNotice{}  

\begin{abstract}
Tree-based speculative decoding accelerates autoregressive large language models by verifying branching multi-token continuations in parallel.
However, in long-horizon generation with large contexts and extended outputs, draft trees lose speedup to two bottlenecks: uncalibrated drafts discard likely continuations under finite tree budgets, while unified masked verification inflates latency with context length and concurrency.
In this paper, we introduce \textbf{\method{}}, a framework that addresses both bottlenecks across draft-tree training and verification.
For training, \method{} distills draft-tree models from soft target distributions over full trajectories, supervising both candidate token selection and path-conditional branch scoring so draft probabilities stay calibrated throughout long generations.
For verification, \method{} decomposes tree attention into an unmasked prefix pass and a masked suffix pass combined via log-sum-exp merging, confining the tree mask to the compact draft tree rather than the full context.
Across Qwen3-4B, 8B, and 14B on reasoning, coding, and agent benchmarks in thinking mode, \method{} consistently achieves the highest acceptance length and delivers up to $4.19\times$ lossless speedup over autoregressive decoding, with strong gains in long-context and concurrent serving.%
\ificmlshowauthors\par\smallskip\noindent{\small\raggedright\textbf{Code:} \url{https://github.com/hzeng2000/Ocyroe}\par}\fi
\end{abstract}

\section{Introduction}
\label{sec:intro}

Long-horizon workloads---from extended chain-of-thought reasoning to multi-turn coding agents---place far heavier demands on LLM inference than short-form chat \citep{wei2022chain,swebench}.
Frontier models across the GPT, Gemini, and DeepSeek families now support million-token context windows and output budgets exceeding $100\text{K}$ tokens for multi-step reasoning and interactive tool use \citep{openai2026gpt5,deepmind2026gemini3,deepseek2026v4}.
For example, enabling thinking mode on Qwen3-4B expands mean MATH-500 outputs by $5.75\times$ to over $4{,}100$ tokens.
Because autoregressive (AR) decoding produces one token per step and is limited by memory bandwidth over weights and the KV cache, end-to-end latency grows with both output length and context size.

\begin{figure}[t]
\centering
\includegraphics[width=\columnwidth]{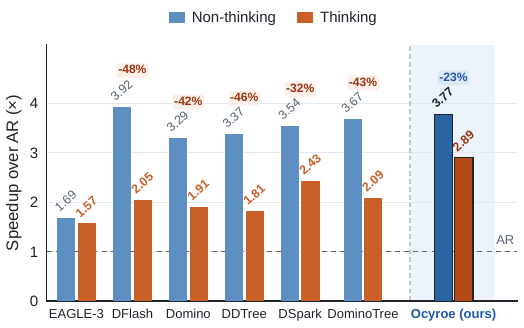}
\caption{Speedup over AR on Qwen3-4B MATH-500 (temperature $1.0$) in non-thinking vs.\ thinking mode. Parallel block and tree drafters lose $32\%$--$48\%$ of their speedup under thinking mode, whereas \method{} maintains strong acceleration in both modes.}
\label{fig:thinking-gap}
\end{figure}

Speculative decoding accelerates AR inference without changing the output distribution by using a lightweight drafter to propose candidate tokens and verifying them in parallel with the target model \citep{stern2018blockwise,leviathan2023fast,chen2023accelerating,kim2023speculative}.
To reduce drafting cost and accept more tokens per step, recent methods predict multi-token blocks in one forward pass \citep{dflash,domino,dspark} and expand them into branching draft trees \citep{dominotree,ddtree}.
On short non-thinking responses, these block and tree drafters achieve $3\times$--$4\times$ speedups over AR decoding.
On long-horizon workloads, however, these gains erode: under extended thinking mode, their speedups drop by $32\%$--$48\%$ (\cref{fig:thinking-gap}), and on long-context coding agent replays, some draft-tree decoders even become slower than standard autoregressive decoding.

This slowdown reflects two distinct challenges in draft-tree speculative decoding, which we analyze quantitatively in \cref{sec:background}.
On the \textbf{learning side}, tree-based drafters operate under a finite verification budget and must shortlist and rank candidate continuations before verification.
Existing drafters are typically trained on short completions or with one-hot targets and decaying auxiliary weights, so their probability estimates drift over long reasoning traces and prune likely target continuations before the target model ever sees them.
On the \textbf{execution side}, standard serving implementations verify draft trees by concatenating the cached prefix and the candidate tree into a single masked attention kernel.
When the context prefix is much longer than the compact draft tree---or when multiple requests run concurrently---applying custom tree masks across the full prefix prevents the main KV-cache scan from using fast unmasked attention kernels.
Because throughput scales with accepted tokens per unit round time, addressing only draft quality or only verification latency leaves much of the speedup unrealized.

We propose \textbf{\method{}}, a speculative decoding framework that improves both draft-tree training and tree verification (\cref{fig:overview}).
For \textbf{training} (\cref{sec:distillation}), \method{} distills draft-tree models from the target model's soft token distributions sampled uniformly across full generated trajectories, keeping supervision active on both candidate token selection and path-conditional branch scoring throughout training.
Preserving soft probability information across late reasoning steps keeps both token pruning and tree pruning calibrated under a fixed verification budget.
For \textbf{verification} (\cref{sec:verification}), \method{} builds on LongSpec's hybrid tree attention \citep{yang2025longspec}.
Every candidate node can attend to the entire committed prefix, so only the tree suffix requires an ancestry mask.
Hybrid tree attention combines the outputs of unmasked FlashAttention on the prefix and masked attention on the suffix via log-sum-exp merging.
For concurrent requests with paged KV caches, \method{} reuses the fixed-shape suffix plan across rounds, updating only page indices and mask bits.

We evaluate \method{} on Qwen3-4B, 8B, and 14B across seven reasoning, coding, agent, and general benchmarks, together with long-context agent replay, concurrent serving, ablations that apply our verifier to other tree decoders, and thinking vs.\ non-thinking comparisons (\cref{sec:eval}).
In thinking mode, \method{} attains the highest mean accepted length $\tau$ on every benchmark and translates it into the highest speedup in nearly all settings, preserving acceleration in long-context and concurrent serving where existing draft-tree methods degrade.
Our main contributions are summarized as follows:
\begin{enumerate}
\item \textbf{Analysis of long-horizon bottlenecks.} We identify and quantify two key sources of slowdown for draft trees on long-horizon workloads: two-stage pruning loss over long trajectories and prefix-dominated verification overhead under long contexts and concurrency.
\item \textbf{Dual-head distillation and decomposed verification.} We introduce full-trajectory dual-head soft distillation to calibrate tree pruning and extend hybrid tree attention to paged, concurrent serving through reusable suffix plans.
\item \textbf{Evaluation across scales and serving settings.} In thinking mode across Qwen3-4B, 8B, and 14B, \method{} attains the highest accepted length on every benchmark and up to $4.19\times$ speedup over AR. On 32K--40K-token agent contexts, where several baselines fall below AR, it remains $1.97\times$ faster than AR, and its verifier accelerates existing tree decoders without retraining.
\end{enumerate}

\section{Background and Motivation}
\label{sec:background}

\subsection{Draft Trees and Target Verification}
\label{sec:bg-tree}

Autoregressive decoding generates one token per forward pass and is bound by memory bandwidth.
Speculative decoding amortizes this cost by proposing multiple draft tokens and verifying them in parallel with the target model, accepting a valid draft prefix plus a bonus token (yielding mean accepted length $\tau \ge 1$ tokens per round) while preserving the target distribution \citep{leviathan2023fast,chen2023accelerating}.
Tree-based methods organize draft candidates into a branching tree $\mathcal{T}$ of $N$ tokens rooted at the last committed token $r$, verifying the entire tree in one pass \citep{miao2024specinfer,chen2024sequoia,wang2024opttree}.
Because decode speed scales as $\tau / t_{\mathrm{round}}$, fast tree speculation requires both high acceptance $\tau$ and low round latency $t_{\mathrm{round}}$.

\begin{figure*}[t]
\centering
\includegraphics[width=\textwidth]{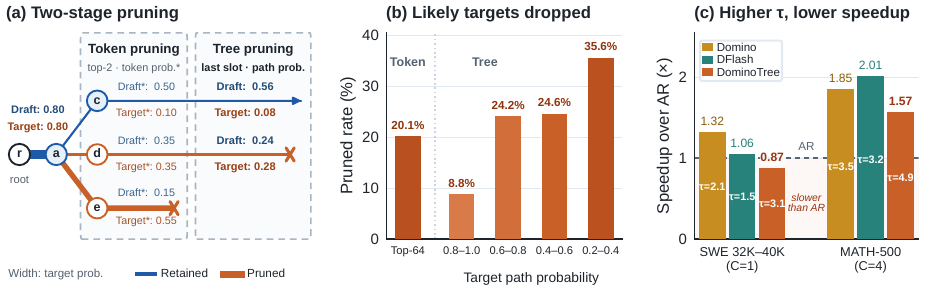}
\caption{Learning and execution bottlenecks of draft trees on long-horizon workloads (Qwen3-4B, thinking, temperature $1.0$). \textbf{(a)}~Two-stage pruning under a finite budget: token pruning shortlists candidates by per-step token probability, while tree pruning ranks surviving branches by cumulative path probability. Both stages can drop likely target continuations. \textbf{(b)}~DominoTree pruning rates across 1,024 validation anchors for top-1 shortlist misses (left) and target paths by probability bin (right). \textbf{(c)}~Despite higher $\tau$, unified tree verification leaves DominoTree with lower speedup than chain and block baselines under long contexts and concurrent serving.}
\label{fig:bottlenecks}
\end{figure*}

To avoid sequential drafting latency, parallel block drafters predict $B$ future positions in one pass from target context features \citep{dflash,domino,dspark}.
Tree extensions such as DominoTree \citep{dominotree} pair a parallel backbone with two heads. The \emph{base head}, which shares the target's frozen LM head, scores candidate tokens at each depth independently; a lightweight GRU \emph{conditional head} then refines these scores using the preceding tokens on each branch.
Under a tree budget of $N$ tokens, building $\mathcal{T}$ involves two pruning stages (\cref{fig:bottlenecks}a):
(i)~\textbf{Token pruning} keeps a compact shortlist of top-scoring tokens per depth under the base head; and
(ii)~\textbf{Tree pruning} expands candidate branches via beam search and keeps the highest-scoring nodes within the budget by cumulative conditional path probability.

Each target attention layer then evaluates all $N$ tree queries over the $L$-token cached prefix and $N$-token suffix under a tree ancestry mask where each node attends only to the prefix, its ancestors, and itself.

\subsection{Learning Bottleneck: Two-Stage Pruning Loss}
\label{sec:bg-pruning}

In long reasoning traces, draft quality degrades because existing drafters are typically trained on short responses, using hard one-hot targets and base-head loss weights that anneal toward zero \citep{domino}.
As a result, the probability estimates of both heads drift over extended thinking trajectories and misrank likely continuations before verification.
Analyzing DominoTree on Qwen3-4B validation thinking trajectories (\cref{fig:bottlenecks}b) reveals substantial losses at \emph{both} pruning stages:
\begin{itemize}
\item \textbf{Token pruning misses likely continuations.} One in five ($20.1\%$) target top-1 tokens falls outside the base head's shortlist; once eliminated here, downstream reranking cannot recover them.
\item \textbf{Tree pruning discards high-probability branches.} Even among surviving candidates, the conditional head drops $8.8\%$--$35.6\%$ of likely target paths (\cref{fig:bottlenecks}b), cutting expected acceptance by nearly a full token ($4.72$ vs.\ $5.66$ for an oracle subset).
\end{itemize}
Addressing this bottleneck requires calibrated soft supervision on \emph{both} heads across full trajectories: token pruning depends on base-head recall, and tree pruning on conditional path ranking.

\subsection{Execution Bottleneck: Prefix-Dominated Verification}
\label{sec:bg-verify}

Even with a well-calibrated drafter, target verification can dominate round latency $t_{\mathrm{round}}$.
In paged serving engines such as SGLang with FlashInfer \citep{sglang,ye2025flashinfer}, tree verification concatenates the $L$-token prefix and $N$-token tree suffix into a single custom-masked $N{\times}(L{+}N)$ attention call.
Yet when $L \gg N$---on long agent histories the prefix holds over $99\%$ of KV entries---tree ancestry constraints apply only inside the compact suffix, and every tree node attends uniformly to the entire committed prefix.
Forcing the prefix through this unified masked call prevents the long KV-cache scan from using fast unmasked FlashAttention; it instead runs a slower custom-masked kernel whose overhead grows with prefix length and concurrency.

\Cref{fig:bottlenecks}c illustrates the resulting speedup inversion on Qwen3-4B.
As SWE-bench contexts grow to 32K--40K tokens, AR step latency increases by $+26\%$ from KV bandwidth alone, whereas DominoTree's round latency jumps by $+74\%$---pushing throughput below AR ($0.87\times$) despite a higher $\tau$ than chain and block baselines.
A similar inversion appears under concurrent serving on MATH-500 (\cref{fig:bottlenecks}c), where DominoTree again attains the highest $\tau$ yet trails simpler drafters as the cost of masked verification accumulates across requests.
Effective long-horizon draft trees therefore require tackling both bottlenecks jointly: calibrating dual-head pruning over full trajectories while decoupling prefix attention from the tree mask.

\section{\method{}}
\label{sec:method}

\begin{figure*}[t]
\centering
\includegraphics[width=\textwidth]{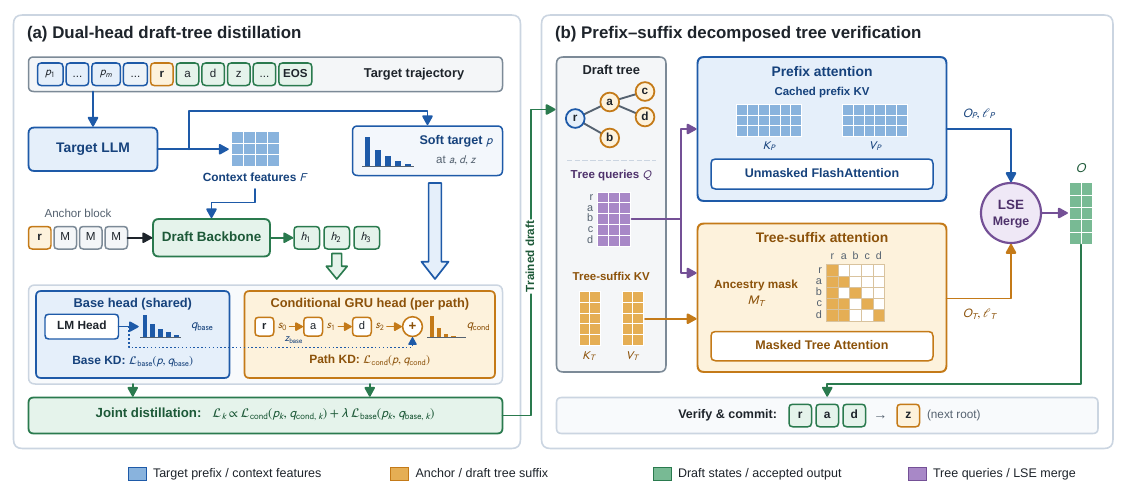}
\caption{Overview of \method{} illustrated on an example tree ($r \to a \to \{c,d\}$, $r \to b$). \textbf{(a)} Dual-head draft-tree distillation: full trajectories provide context features $F$ and top-$K$ soft target distributions $p$; the base head and the path-conditional GRU head are jointly distilled with a fixed auxiliary weight $\lambda$ so that both token pruning and tree pruning remain calibrated. \textbf{(b)} Prefix--suffix decomposed tree verification: tree queries $Q$ attend to the cached prefix $K_P, V_P$ via unmasked FlashAttention and to the tree tokens' own keys and values $K_T, V_T$ via masked tree attention under ancestry mask $M_T$, then combine via LSE merging to verify and commit the accepted path.}
\label{fig:overview}
\end{figure*}

\subsection{Method Overview}
\label{sec:overview}

\method{} keeps the parallel draft-tree pipeline of \cref{sec:bg-tree}---a block backbone that drafts $B$ positions in one pass, a base head for token pruning, and a path-conditional head for tree pruning---and changes how the drafter is trained and how the target verifies its trees (\cref{fig:overview}).
\emph{Dual-head draft-tree distillation} (\cref{sec:distillation}) supervises both heads with soft target distributions over complete trajectories, so that both pruning stages stay calibrated late into long generations.
\emph{Prefix--suffix decomposed tree verification} (\cref{sec:verification}) splits each tree-attention call into an unmasked pass over the cached prefix and a fixed-shape masked pass over the draft tree, merged exactly through log-sum-exp (LSE) states.
The verifier also applies to other tree decoders without retraining.

\subsection{Dual-Head Draft-Tree Distillation}
\label{sec:distillation}

\paragraph{Full-trajectory anchor sampling.}
Each target model builds its own training corpus in the generation mode it will serve: prompts from math, code, and dialogue datasets (Nemotron post-training data, CodeAlpaca, ShareGPT, and UltraChat \citep{ding2023ultrachat}), filtered for overlap with the evaluation benchmarks, are completed by the target to \texttt{EOS}, yielding about 50K training trajectories per target.
Training contexts thus follow the distribution the drafter encounters at inference.
A long thinking trace moves through problem setup, multi-step derivation, self-verification, and final synthesis, and the target's entropy and branching patterns shift across these phases.
Rather than truncating rollouts to early windows, we sample training anchors uniformly over each complete trajectory, so late reasoning receives supervision in proportion to its share of decoding steps.
Teacher context features $F$ and top-$K$ distributions are computed on the fly during training, avoiding logit storage for long trajectories.

\paragraph{Dual-head soft distillation.}
At each anchor, the backbone drafts the next $B$ positions in one pass, conditioned on the context features $F$.
At each depth $k$, the base head gives a distribution $q_{\mathrm{base},k}$ that does not depend on the tokens drafted before depth $k$, and the conditional head, run along the reference continuation, refines it into a path-conditional distribution $q_{\mathrm{cond},k}$ (identical at $k{=}1$).
Both heads are distilled toward the target distribution $p_k$, restricted to its top-$K$ tokens.
With $\mathcal{L}_{\mathrm{base},k}$ and $\mathcal{L}_{\mathrm{cond},k}$ denoting the soft cross-entropy from $p_k$ to each head, we minimize
\begin{equation}
\label{eq:joint-loss}
\mathcal{L} = \frac{1}{Z} \sum_{k=1}^{B} \gamma^{k-1}\,
\frac{\mathcal{L}_{\mathrm{cond},k} + \lambda\,\mathcal{L}_{\mathrm{base},k}}{1 + \lambda},
\end{equation}
where $\gamma$ is a geometric depth decay, $Z=\sum_{k}\gamma^{k-1}$ normalizes the depth weights, and $\lambda$ is a \emph{fixed} auxiliary weight; $\mathcal{L}$ is averaged over training anchors.
Soft targets preserve the target's relative preference among competing tokens, which is exactly what ranking sibling branches requires; a one-hot label keeps only the single sampled token.
Domino anneals the base-head weight to zero; we keep $\lambda$ fixed because both heads matter at inference (\cref{sec:bg-pruning}): the base head decides which tokens survive token pruning, and the conditional head ranks paths for tree pruning.
For backbones without a conditional head, we attach a GRU head with a zero-initialized output layer, so training starts from the base distribution.
We select checkpoints by mean reference-path advance on validation trajectories.

\subsection{Prefix--Suffix Decomposed Tree Verification}
\label{sec:verification}

\paragraph{Attention decomposition.}
Let $Q \in \mathbb{R}^{N \times d}$ denote the $N$ tree queries evaluated against cached prefix keys and values $K_P, V_P \in \mathbb{R}^{L \times d}$ (positions $1,\dots,L$) and the keys and values of the $N$ tree tokens $K_T, V_T \in \mathbb{R}^{N \times d}$ under binary ancestry mask $M_T \in \{0,1\}^{N \times N}$.
Although LLM decoding is globally causal, \emph{every} candidate node in $\mathcal{T}$ occupies a sequence position after all $L$ committed prefix tokens.
The full visibility mask therefore partitions into $[\,\mathbf{1}_{N \times L} \mid M_T\,]$: all query--prefix pairs are visible, and all tree ancestry constraints reside inside the $N{\times}N$ suffix.
This partition separates softmax attention into an unmasked prefix pass and a masked suffix pass returning partial outputs and row-wise log-sum-exp normalizers $\ell_P, \ell_T \in \mathbb{R}^N$:
\begin{equation}
\label{eq:decomp-attn}
\begin{aligned}
(O_P, \ell_P) &= \mathrm{Attn}(Q, K_P, V_P), \\
(O_T, \ell_T) &= \mathrm{Attn}_{M_T}(Q, K_T, V_T).
\end{aligned}
\end{equation}
With $m = \max(\ell_P, \ell_T)$ elementwise, the full-sequence attention output is recovered without approximation via row-wise LSE state merging, as in shared-prefix and hybrid tree attention \citep{dao2022flashattention,dao2024flashattention2,juravsky2024hydragen,ye2025flashinfer,yang2025longspec}:
\begin{equation}
\label{eq:lse-merge}
O = \frac{e^{\ell_P - m} O_P + e^{\ell_T - m} O_T}{e^{\ell_P - m} + e^{\ell_T - m}}.
\end{equation}
Since $L \gg N$ in long-horizon decoding, nearly all KV traffic now goes through a standard unmasked FlashAttention kernel, and the custom mask touches only the $N$ suffix keys; the merge itself is a single elementwise pass over the $N$ output rows.
The decomposition changes only how attention is computed, not what is accepted: against unified masked tree attention on randomized tree masks and prefix lengths, its outputs are bitwise identical.

\begin{algorithm}[t]
\caption{Prefix--Suffix Decomposed Tree Verification}
\label{alg:verify}
\small
\begin{algorithmic}[1]
\REQUIRE Batch of $C$ requests, host prefix lengths $\{L_c\}_{c=1}^C$, paged KV $(K_P, V_P)$, cached suffix plan $\Pi_T$ (width $N$)
\STATE Draft tree $\mathcal{T}_c$ of $N$ tokens and mask $M_{T,c}$ per request
\STATE Update suffix page indices and packed $\{M_{T,c}\}$ in place; plan prefix wrapper $\Pi_P$ from host $\{L_c\}$
\FOR{each target transformer layer}
    \STATE Project $Q, K_T, V_T$ ($C{\cdot}N$ slots); write $(K_T, V_T)$ to KV pages
    \STATE $(O_P, \ell_P) \leftarrow \mathrm{FlashAttn}(Q, K_P, V_P; \Pi_P)$
    \STATE $(O_T, \ell_T) \leftarrow \mathrm{TreeAttn}_{M_T}(Q, K_T, V_T; \Pi_T)$
    \STATE $O \leftarrow \mathrm{MergeLSE}(O_P, \ell_P, O_T, \ell_T)$ via \cref{eq:lse-merge}
\ENDFOR
\STATE Verify tree logits, commit accepted KV pages, advance $\{L_c\}$
\end{algorithmic}
\end{algorithm}

\paragraph{Paged serving with suffix plan reuse.}
Deploying this split in a paged serving engine with CUDA graphs and concurrent batching requires avoiding per-round kernel replanning.
With single-token KV paging \citep{kwon2023vllm}, however, the suffix pass has query and KV width $N$ for every request, independent of the prefix length.
\method{} therefore plans the masked suffix kernel $\Pi_T$ once at CUDA-graph capture and reuses it across rounds, updating only suffix page indices and packed $N{\times}N$ masks in place, while the prefix pass $\Pi_P$ is planned from host-side prefix lengths like an ordinary decoding step (\cref{alg:verify}).
Per-round host work thus stays at the level of unified verification, and round time grows with $L$ only through the unmasked KV scan, as in AR decoding, while the masked suffix costs $O(N^2)$ regardless of $L$.
The decomposition operates only on $(Q, K, V, M_T)$ inside the attention backend, so it requires no change to the drafter.

\begin{table*}[t]
\caption{Speedup over autoregressive decoding (AR) and mean accepted length $\tau$ in thinking mode. AR rows report absolute decode throughput (tok/s); bold marks the best value per column. GPQA: GPQA-Diamond; LCB: LiveCodeBench-v6; SWE: SWE-bench Verified.}
\label{tab:main}
\centering
\fontsize{6.65}{7.85}\selectfont
\setlength{\tabcolsep}{0.75pt}
\renewcommand{\arraystretch}{1.05}
\begin{tabularx}{\textwidth}{@{}l*{12}{ST}@{}}
\toprule
\multirow{3}{*}[-4.5pt]{Method} & \multicolumn{2}{c}{\multirow{2}{*}[-2pt]{\hspace{3pt}MATH-500}} & \multicolumn{2}{c}{\multirow{2}{*}[-2pt]{\hspace{3pt}AIME 24}} & \multicolumn{2}{c}{\multirow{2}{*}[-2pt]{\hspace{3pt}AIME 25}} & \multicolumn{2}{c}{\multirow{2}{*}[-2pt]{\hspace{3pt}GPQA}} & \multicolumn{2}{c}{\multirow{2}{*}[-2pt]{\hspace{3pt}LCB}} & \multicolumn{2}{c}{\multirow{2}{*}[-2pt]{\hspace{3pt}SWE}} & \multicolumn{12}{c}{\hspace{3pt}Spec-Bench} \\
\cmidrule(l{4.5pt}r{0pt}){14-25}
 & \multicolumn{2}{c}{} & \multicolumn{2}{c}{} & \multicolumn{2}{c}{} & \multicolumn{2}{c}{} & \multicolumn{2}{c}{} & \multicolumn{2}{c}{} & \multicolumn{2}{c}{\hspace{3pt}MT-B.} & \multicolumn{2}{c}{\hspace{3pt}Trans.} & \multicolumn{2}{c}{\hspace{3pt}Sum.} & \multicolumn{2}{c}{\hspace{3pt}QA} & \multicolumn{2}{c}{\hspace{3pt}Math} & \multicolumn{2}{c}{\hspace{3pt}RAG} \\
\cmidrule(l{4.5pt}r{0.5pt}){2-3}\cmidrule(l{4.5pt}r{0.5pt}){4-5}\cmidrule(l{4.5pt}r{0.5pt}){6-7}\cmidrule(l{4.5pt}r{0.5pt}){8-9}\cmidrule(l{4.5pt}r{0.5pt}){10-11}\cmidrule(l{4.5pt}r{0.5pt}){12-13}\cmidrule(l{4.5pt}r{0.5pt}){14-15}\cmidrule(l{4.5pt}r{0.5pt}){16-17}\cmidrule(l{4.5pt}r{0.5pt}){18-19}\cmidrule(l{4.5pt}r{0.5pt}){20-21}\cmidrule(l{4.5pt}r{0.5pt}){22-23}\cmidrule(l{4.5pt}){24-25}
 & Spd. & $\tau$ & Spd. & $\tau$ & Spd. & $\tau$ & Spd. & $\tau$ & Spd. & $\tau$ & Spd. & $\tau$ & Spd. & $\tau$ & Spd. & $\tau$ & Spd. & $\tau$ & Spd. & $\tau$ & Spd. & $\tau$ & Spd. & $\tau$ \\
\midrule
\multicolumn{25}{@{}c@{}}{\textbf{Qwen3-4B}} \\
\midrule
AR & \multicolumn{2}{c}{\hspace{3pt}222.6} & \multicolumn{2}{c}{\hspace{3pt}208.2} & \multicolumn{2}{c}{\hspace{3pt}204.1} & \multicolumn{2}{c}{\hspace{3pt}219.8} & \multicolumn{2}{c}{\hspace{3pt}212.4} & \multicolumn{2}{c}{\hspace{3pt}199.5} & \multicolumn{2}{c}{\hspace{3pt}229.6} & \multicolumn{2}{c}{\hspace{3pt}235.4} & \multicolumn{2}{c}{\hspace{3pt}233.2} & \multicolumn{2}{c}{\hspace{3pt}234.3} & \multicolumn{2}{c}{\hspace{3pt}231.5} & \multicolumn{2}{c}{\hspace{3pt}232.2} \\
EAGLE-3 & 1.57$\times$ & 2.71 & 1.55$\times$ & 2.71 & 1.55$\times$ & 2.69 & 1.51$\times$ & 2.58 & 1.54$\times$ & 2.67 & 1.42$\times$ & 2.62 & 1.56$\times$ & 2.66 & 1.38$\times$ & 2.38 & 1.41$\times$ & 2.41 & 1.49$\times$ & 2.55 & 1.62$\times$ & 2.81 & 1.54$\times$ & 2.64 \\
DFlash & 2.05$\times$ & 3.21 & 1.75$\times$ & 2.66 & 1.61$\times$ & 2.45 & 1.67$\times$ & 2.55 & 1.57$\times$ & 2.43 & 1.39$\times$ & 2.11 & 1.80$\times$ & 2.77 & 1.83$\times$ & 2.83 & 1.45$\times$ & 2.24 & 1.55$\times$ & 2.43 & 2.01$\times$ & 3.16 & 1.71$\times$ & 2.66 \\
Domino & 1.91$\times$ & 3.52 & 1.76$\times$ & 3.14 & 1.69$\times$ & 3.04 & 1.54$\times$ & 2.79 & 1.70$\times$ & 2.98 & 1.66$\times$ & 2.85 & 1.71$\times$ & 3.04 & 1.69$\times$ & 3.02 & 1.40$\times$ & 2.50 & 1.50$\times$ & 2.68 & 2.03$\times$ & 3.61 & 1.69$\times$ & 3.01 \\
DominoTree & 2.09$\times$ & 4.94 & 1.67$\times$ & 4.47 & 1.68$\times$ & 4.44 & 1.71$\times$ & 4.02 & 1.67$\times$ & 4.29 & 1.45$\times$ & 4.06 & 1.95$\times$ & 4.62 & 1.90$\times$ & 4.25 & 1.62$\times$ & 3.59 & 1.76$\times$ & 3.95 & 2.21$\times$ & 4.99 & 1.94$\times$ & 4.29 \\
DDTree & 1.81$\times$ & 4.44 & 1.37$\times$ & 3.78 & 1.29$\times$ & 3.60 & 1.51$\times$ & 3.68 & 1.36$\times$ & 3.58 & 1.06$\times$ & 3.05 & 1.70$\times$ & 3.87 & 1.75$\times$ & 3.92 & 1.41$\times$ & 3.15 & 1.49$\times$ & 3.43 & 1.86$\times$ & 4.36 & 1.64$\times$ & 3.77 \\
DSpark & 2.43$\times$ & 3.88 & 2.24$\times$ & 3.55 & 2.29$\times$ & 3.55 & 2.08$\times$ & 3.31 & 2.12$\times$ & 3.37 & 1.29$\times$ & 3.01 & 2.11$\times$ & 3.42 & 2.02$\times$ & 3.30 & 1.72$\times$ & 2.81 & \textbf{2.27}$\times$ & 3.78 & 2.40$\times$ & 3.90 & \textbf{2.10}$\times$ & 3.42 \\
\rowcolor{ocyroerow}
\method{} & \textbf{2.89}$\times$ & \textbf{6.41} & \textbf{2.71}$\times$ & \textbf{6.08} & \textbf{2.75}$\times$ & \textbf{6.15} & \textbf{2.09}$\times$ & \textbf{4.73} & \textbf{2.53}$\times$ & \textbf{5.69} & \textbf{2.18}$\times$ & \textbf{4.88} & \textbf{2.18}$\times$ & \textbf{4.96} & \textbf{2.14}$\times$ & \textbf{4.92} & \textbf{1.76}$\times$ & \textbf{4.04} & 1.88$\times$ & \textbf{4.31} & \textbf{2.69}$\times$ & \textbf{6.15} & 2.09$\times$ & \textbf{4.76} \\
\midrule
\multicolumn{25}{@{}c@{}}{\textbf{Qwen3-8B}} \\
\midrule
AR & \multicolumn{2}{c}{\hspace{3pt}146.4} & \multicolumn{2}{c}{\hspace{3pt}113.4} & \multicolumn{2}{c}{\hspace{3pt}117.4} & \multicolumn{2}{c}{\hspace{3pt}141.5} & \multicolumn{2}{c}{\hspace{3pt}142.6} & \multicolumn{2}{c}{\hspace{3pt}137.0} & \multicolumn{2}{c}{\hspace{3pt}150.3} & \multicolumn{2}{c}{\hspace{3pt}152.6} & \multicolumn{2}{c}{\hspace{3pt}151.7} & \multicolumn{2}{c}{\hspace{3pt}151.6} & \multicolumn{2}{c}{\hspace{3pt}150.7} & \multicolumn{2}{c}{\hspace{3pt}151.4} \\
EAGLE-3 & 1.77$\times$ & 2.68 & 2.15$\times$ & 2.64 & 2.07$\times$ & 2.67 & 1.76$\times$ & 2.56 & 1.76$\times$ & 2.69 & 1.66$\times$ & 2.57 & 1.73$\times$ & 2.59 & 1.59$\times$ & 2.38 & 1.60$\times$ & 2.40 & 1.62$\times$ & 2.42 & 1.83$\times$ & 2.74 & 1.75$\times$ & 2.62 \\
DFlash & 2.19$\times$ & 3.16 & 2.17$\times$ & 2.52 & 1.97$\times$ & 2.40 & 1.80$\times$ & 2.51 & 1.56$\times$ & 2.26 & 1.47$\times$ & 2.11 & 1.87$\times$ & 2.68 & 1.90$\times$ & 2.74 & 1.55$\times$ & 2.23 & 1.64$\times$ & 2.36 & 2.17$\times$ & 3.13 & 1.78$\times$ & 2.56 \\
Domino & 1.96$\times$ & 3.62 & 2.53$\times$ & 3.27 & 2.49$\times$ & 3.31 & 1.88$\times$ & 2.88 & 1.85$\times$ & 2.93 & 1.79$\times$ & 2.87 & 1.87$\times$ & 2.98 & 1.89$\times$ & 3.02 & 1.61$\times$ & 2.58 & 1.65$\times$ & 2.63 & 2.27$\times$ & 3.62 & 1.88$\times$ & 3.00 \\
DominoTree & 2.53$\times$ & 5.00 & 2.77$\times$ & 4.65 & 2.48$\times$ & 4.73 & 2.16$\times$ & 4.14 & 2.00$\times$ & 4.21 & 1.76$\times$ & 4.06 & 2.24$\times$ & 4.27 & 2.25$\times$ & 4.20 & 1.94$\times$ & 3.62 & 2.01$\times$ & 3.74 & 2.63$\times$ & 4.98 & 2.27$\times$ & 4.25 \\
DDTree & 2.00$\times$ & 4.46 & 2.11$\times$ & 3.73 & 1.86$\times$ & 3.59 & 1.82$\times$ & 3.60 & 1.54$\times$ & 3.36 & 1.32$\times$ & 3.08 & 2.01$\times$ & 3.81 & 2.06$\times$ & 3.83 & 1.72$\times$ & 3.19 & 1.77$\times$ & 3.27 & 2.35$\times$ & 4.39 & 1.97$\times$ & 3.66 \\
DSpark & 2.72$\times$ & 3.94 & 2.98$\times$ & 3.68 & 3.01$\times$ & 3.73 & 2.41$\times$ & 3.36 & 2.38$\times$ & 3.43 & 2.13$\times$ & 3.07 & 2.33$\times$ & 3.39 & 2.20$\times$ & 3.26 & 1.94$\times$ & 2.83 & 2.11$\times$ & 3.06 & 2.68$\times$ & 3.95 & 2.30$\times$ & 3.40 \\
\rowcolor{ocyroerow}
\method{} & \textbf{3.58}$\times$ & \textbf{6.46} & \textbf{4.19}$\times$ & \textbf{6.14} & \textbf{3.96}$\times$ & \textbf{6.10} & \textbf{2.78}$\times$ & \textbf{4.84} & \textbf{2.97}$\times$ & \textbf{5.39} & \textbf{2.63}$\times$ & \textbf{4.86} & \textbf{2.68}$\times$ & \textbf{4.84} & \textbf{2.73}$\times$ & \textbf{4.93} & \textbf{2.26}$\times$ & \textbf{4.08} & \textbf{2.30}$\times$ & \textbf{4.13} & \textbf{3.33}$\times$ & \textbf{6.03} & \textbf{2.57}$\times$ & \textbf{4.64} \\
\midrule
\multicolumn{25}{@{}c@{}}{\textbf{Qwen3-14B}} \\
\midrule
AR & \multicolumn{2}{c}{\hspace{3pt}87.7} & \multicolumn{2}{c}{\hspace{3pt}85.1} & \multicolumn{2}{c}{\hspace{3pt}84.5} & \multicolumn{2}{c}{\hspace{3pt}87.5} & \multicolumn{2}{c}{\hspace{3pt}85.8} & \multicolumn{2}{c}{\hspace{3pt}85.2} & \multicolumn{2}{c}{\hspace{3pt}88.4} & \multicolumn{2}{c}{\hspace{3pt}86.5} & \multicolumn{2}{c}{\hspace{3pt}89.1} & \multicolumn{2}{c}{\hspace{3pt}89.7} & \multicolumn{2}{c}{\hspace{3pt}89.4} & \multicolumn{2}{c}{\hspace{3pt}88.8} \\
EAGLE-3 & 1.92$\times$ & 2.64 & 1.85$\times$ & 2.57 & 1.85$\times$ & 2.60 & 1.74$\times$ & 2.35 & 1.78$\times$ & 2.46 & 1.69$\times$ & 2.49 & 1.76$\times$ & 2.34 & 1.70$\times$ & 2.20 & 1.50$\times$ & 2.01 & 1.58$\times$ & 2.13 & 1.90$\times$ & 2.55 & 1.64$\times$ & 2.20 \\
DFlash & 2.56$\times$ & 3.31 & 2.46$\times$ & 3.16 & 2.51$\times$ & 3.24 & 2.04$\times$ & 2.64 & 2.18$\times$ & 2.80 & 2.14$\times$ & 2.78 & 2.12$\times$ & 2.72 & 2.21$\times$ & 2.76 & 1.86$\times$ & 2.39 & 1.90$\times$ & 2.46 & 2.48$\times$ & 3.21 & 2.09$\times$ & 2.68 \\
DDTree & 2.72$\times$ & 4.35 & 2.46$\times$ & 4.24 & 2.46$\times$ & 4.32 & 2.27$\times$ & 3.62 & 2.31$\times$ & 3.88 & 2.16$\times$ & 3.83 & 2.43$\times$ & 3.74 & 2.53$\times$ & 3.72 & 2.14$\times$ & 3.27 & 2.21$\times$ & 3.39 & 2.71$\times$ & 4.19 & 2.38$\times$ & 3.64 \\
DSpark & 2.95$\times$ & 3.96 & 2.86$\times$ & 3.78 & 2.89$\times$ & 3.80 & 2.47$\times$ & 3.26 & 2.63$\times$ & 3.46 & 2.42$\times$ & 3.24 & 2.54$\times$ & 3.34 & 2.57$\times$ & 3.27 & 2.21$\times$ & 2.91 & 2.30$\times$ & 3.05 & 2.95$\times$ & 3.91 & 2.53$\times$ & 3.33 \\
\rowcolor{ocyroerow}
\method{} & \textbf{4.12}$\times$ & \textbf{6.48} & \textbf{3.81}$\times$ & \textbf{5.96} & \textbf{3.93}$\times$ & \textbf{6.15} & \textbf{2.91}$\times$ & \textbf{4.52} & \textbf{3.44}$\times$ & \textbf{5.38} & \textbf{3.00}$\times$ & \textbf{4.77} & \textbf{3.08}$\times$ & \textbf{4.76} & \textbf{3.25}$\times$ & \textbf{4.86} & \textbf{2.57}$\times$ & \textbf{3.98} & \textbf{2.67}$\times$ & \textbf{4.16} & \textbf{3.80}$\times$ & \textbf{5.92} & \textbf{2.91}$\times$ & \textbf{4.50} \\
\bottomrule
\end{tabularx}
\end{table*}

\section{Experiments}
\label{sec:eval}

\subsection{Experimental Setup}
\label{sec:setup}

\paragraph{Models and benchmarks.}
We use Qwen3-4B, 8B, and 14B \citep{yang2025qwen3} as target models and evaluate them in thinking mode at temperature $1.0$, generating until \texttt{EOS} or the context limit.
The benchmarks cover math reasoning (MATH-500 \citep{math}, AIME 2024 and 2025), scientific question answering (GPQA-Diamond \citep{gpqa}), code generation (LiveCodeBench-v6 \citep{livecodebench}), agentic coding (SWE-bench Verified \citep{swebench}, replayed from official agent histories), and six Spec-Bench categories \citep{specbench}, including MT-Bench \citep{zheng2023mtbench}.
We additionally evaluate Qwen3-4B in non-thinking mode.

\paragraph{Baselines and implementation.}
We compare against AR decoding and six speculative decoders with official checkpoints: EAGLE-3 \citep{eagle3}, DFlash \citep{dflash}, Domino \citep{domino}, DominoTree \citep{dominotree}, DDTree \citep{ddtree}, and DSpark \citep{dspark}.
All methods run in SGLang on a single H100 GPU in BF16 with common sampling settings.
Following DominoTree, \method{} drafts blocks of $B{=}16$ tokens and verifies 32-node trees.
Drafters train with top-128 soft targets, initialized from Domino on 4B/8B and from DFlash on 14B, where no Domino checkpoint exists.

\paragraph{Metrics.}
We report decode speedup over AR and mean accepted length $\tau$, together with request latency, time to first token (TTFT), and task accuracy.
For concurrent serving, we keep $C$ requests in flight and report steady-state system throughput over a 300-second window.
Full training and runtime configurations, the setup of the pruning analysis and the exactness test, and extended per-benchmark tables are provided in \cref{sec:app-config,sec:app-results}.

\subsection{Main Results}
\label{sec:main-results}

\Cref{tab:main} compares all methods in thinking mode.
\method{} attains the highest $\tau$ in all 36 model--benchmark settings and the highest speedup in 34 of them.
Averaged over the 12 benchmarks (geometric mean), it is $2.30\times$, $2.94\times$, and $3.25\times$ faster than AR on Qwen3-4B, 8B, and 14B, and $1.11\times$, $1.22\times$, and $1.25\times$ faster than DSpark, the baseline with the highest average speedup.

\paragraph{Comparison with tree drafters.}
Existing draft trees accept more tokens per round than chain and block drafters but do not decode faster.
DominoTree and DDTree exceed DSpark's $\tau$ on nearly every benchmark, yet DominoTree is slower than DSpark in 22 of its 24 settings and DDTree in all 36.
Both verify 32-node trees through a unified masked kernel, whereas DSpark verifies only 8 slots, so their extra acceptance does not pay for the longer rounds.
\method{} keeps DominoTree's architecture and tree budget, isolating our two components: on 4B and 8B, it raises $\tau$ over DominoTree by about $20\%$ and speed by $28\%$--$32\%$ (geometric mean); speed grows more than $\tau$ because decomposed verification also shortens each round.

\paragraph{Effect of model scale.}
\begin{table*}[t]
\caption{Ablations on Qwen3-4B MATH-500. \textbf{(a)} Removing draft distillation, decomposed verification, or both (which recovers DominoTree). \textbf{(b)} Training data and objective, all evaluated with decomposed verification; ``1 ep'' denotes one training epoch.}
\label{tab:ablation}
\centering
\fontsize{7.6}{9.2}\selectfont
\renewcommand{\arraystretch}{1.08}
\begin{minipage}[t]{0.486\textwidth}
\centering
\setlength{\tabcolsep}{4.8pt}
\textbf{(a) Component ablation}\\[2.5pt]
\begin{tabularx}{\linewidth}{@{}Lrrr@{}}
\toprule
Configuration & $\tau$ & Rd (ms) & Tok/s \\
\midrule
\rowcolor{ocyroerow} \method{} & 6.41 & 9.95 & \textbf{644.3} \\
w/o draft distillation & 4.95 & 9.81 & 504.4 \\
w/o decomposed verification & 6.44 & 10.65 & 604.8 \\
w/o both (DominoTree) & 4.94 & 10.61 & 465.2 \\
\bottomrule
\end{tabularx}
\end{minipage}\hfill
\begin{minipage}[t]{0.486\textwidth}
\centering
\setlength{\tabcolsep}{4.0pt}
\textbf{(b) Training ablation}\\[2.5pt]
\begin{tabularx}{\linewidth}{@{}Lrrrr@{}}
\toprule
Training setup & Val.\,KL & Val.\,adv. & $\tau$ & Tok/s \\
\midrule
Domino (step 0) & 1.820 & 4.92 & 4.95 & 504.4 \\
One-hot, annealed $\lambda$ (1 ep) & 1.369 & 5.70 & 6.03 & 602.9 \\
Soft KD, fixed $\lambda$ (1 ep) & 1.350 & 5.73 & 6.06 & 615.5 \\
\rowcolor{ocyroerow} Soft KD, fixed $\lambda$ (\method{}) & \textbf{1.222} & \textbf{6.01} & \textbf{6.41} & \textbf{644.3} \\
\bottomrule
\end{tabularx}
\end{minipage}
\end{table*}

The margin over DSpark grows with model size: on MATH-500, it rises from $1.19\times$ on 4B to $1.32\times$ on 8B and $1.40\times$ on 14B.
Factoring decode speed into $\tau$ and per-round time explains this trend: \method{} accepts about $1.64\times$ more tokens per round than DSpark at every scale, but each round costs more because it drafts and verifies a 32-node tree instead of an 8-token chain.
This round-time premium shrinks from $1.39\times$ on 4B to $1.25\times$ on 8B and $1.17\times$ on 14B, because the target forward pass increasingly dominates each round and makes the extra tree tokens relatively cheap.
This also explains the two exceptions, Spec-Bench QA and RAG on 4B, where \method{}'s acceptance edge over DSpark ($1.14\times$, $1.39\times$) does not offset the 4B round-time premium.

\paragraph{Effect of task type.}
Speedups are largest on math reasoning ($2.7\times$--$4.2\times$ AR), where \method{} accepts about six tokens per round.
They are smallest on Spec-Bench summarization and QA ($1.8\times$--$2.7\times$), where $\tau$ drops to about four for \method{} and below four for every baseline.
Long math derivations are regular, whereas open-ended answers admit more plausible continuations at each step, which lowers acceptance for all drafters.

\begin{table}[!ht]
\caption{Mean TTFT, end-to-end request latency (E2E), and solved problems (/500) on MATH-500 (thinking, $T=1.0$).}
\label{tab:latency-summary}
\centering
\fontsize{7.7}{9.0}\selectfont
\setlength{\tabcolsep}{4pt}
\renewcommand{\arraystretch}{1.03}
\begin{tabularx}{\columnwidth}{@{}lLrrr@{}}
\toprule
Target & Method & TTFT (ms) & E2E (s) & Solved \\
\midrule
Qwen3-4B & AR & 14.1 & 18.59 & 479 \\
 & DSpark & 17.9 & 7.78 & 478 \\
\rowcolor{ocyroerow}
 & \method{} & 16.6 & \textbf{6.58} & 478 \\
\midrule
Qwen3-8B & AR & 14.0 & 32.54 & 483 \\
 & DSpark & 19.1 & 11.91 & 488 \\
\rowcolor{ocyroerow}
 & \method{} & 14.8 & \textbf{8.98} & 482 \\
\midrule
Qwen3-14B & AR & 22.3 & 45.95 & 488 \\
 & DSpark & 29.6 & 15.23 & 487 \\
\rowcolor{ocyroerow}
 & \method{} & 22.1 & \textbf{11.22} & 488 \\
\bottomrule
\end{tabularx}
\end{table}

\paragraph{Latency and accuracy.}
Faster decoding carries over to request latency (\cref{tab:latency-summary}): on MATH-500, \method{} reduces mean end-to-end latency by $65\%$--$76\%$ relative to AR and by $15\%$--$26\%$ relative to DSpark, while TTFT stays close to AR.
Solved counts remain within sampling variance of AR, as expected from lossless verification, with no repetitions and no extra truncations beyond AR on MATH-500.

\subsection{Ablation Studies}
\label{sec:ablation}

\paragraph{Component ablation.}
\Cref{tab:ablation}a removes each component on Qwen3-4B MATH-500.
The two components improve different factors of decode speed: distillation raises $\tau$ from $4.95$ to $6.41$ at nearly unchanged round time, whereas decomposed verification leaves $\tau$ unchanged and shortens each round.
Their gains therefore compound, reaching $+38.5\%$ throughput over DominoTree.
On these ${\sim}4$K-token contexts, verification contributes the smaller share; its share grows with context length and concurrency (\cref{sec:scaling}).

\paragraph{Training ablation.}
\Cref{tab:ablation}b separates the effect of training data from that of the objective.
Training on full thinking trajectories brings the largest improvement, and replacing one-hot targets and an annealed $\lambda$ with soft targets and a fixed $\lambda$ improves validation KL, validation advance, and throughput further.
Repeating the pruning analysis of \cref{sec:bg-pruning} with the converged draft confirms the mechanism: the top-1 shortlist miss rate drops from $20.1\%$ to $14.9\%$, the fraction of paths with target probability $\ge 0.8$ discarded by tree pruning falls from $8.8\%$ to $5.1\%$, and the expected acceptance of the pruned tree rises from $4.72$ to $5.79$.

\paragraph{Decomposed verification for tree baselines.}
Because the verifier is independent of the drafter, it can replace the unified verifier of tree baselines without retraining (\cref{fig:scaling}c).
On MATH-500, it speeds up DominoTree by $8.4\%$ and DDTree by $6.3\%$, while EAGLE-3 (tree) gains $0.8\%$.
Both 32-node single-pass drafters gain substantially because wide trees amplify prefix-masking cost, whereas EAGLE-3's 16-slot tree and three sequential draft steps leave prefix attention a small share of round time.

\subsection{Long-Context and Concurrent Serving}
\label{sec:scaling}

\begin{figure*}[t]
\centering
\includegraphics[width=\textwidth]{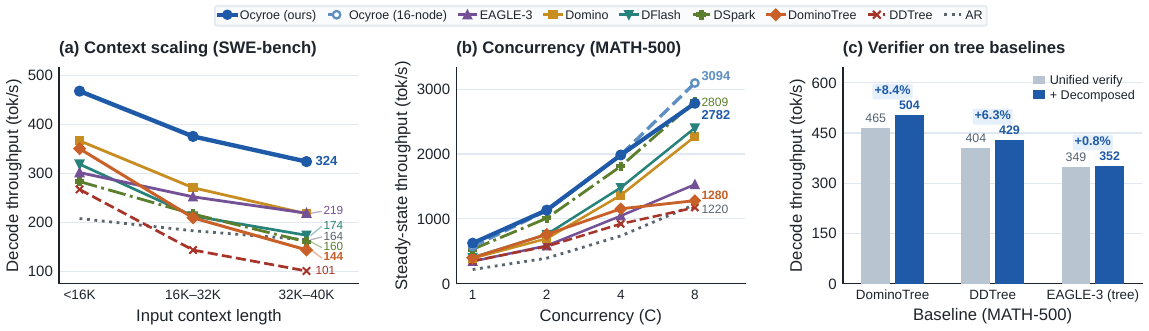}
\caption{Scaling and generalization on Qwen3-4B. \textbf{(a)}~SWE-bench replay throughput by input context length. \textbf{(b)}~Steady-state throughput on MATH-500 as concurrency $C$ grows. \textbf{(c)}~Tree baselines with their unified verifier replaced by \method{}'s decomposed verifier, without retraining.}
\label{fig:scaling}
\end{figure*}

\paragraph{Long-context scaling.}
\Cref{fig:scaling}a groups SWE-bench replay calls by context length.
At 32K--40K tokens, DominoTree, DDTree, and DSpark fall below AR, whereas \method{} remains $1.97\times$ faster than AR and $1.48\times$ faster than the fastest baseline in this bucket, EAGLE-3.
Both components contribute: distillation keeps $\tau$ above $4.4$ in the longest bucket, where DominoTree drops to $3.1$.
Decomposed verification limits round-time growth from the shortest to the longest bucket to $28\%$, close to the $26\%$ that AR incurs from KV bandwidth alone, whereas unified verification grows by $74\%$.
On a 1,089-call SWE-bench subset with the \method{} draft held fixed (\cref{sec:app-swe}), its gain over unified verification rises with context length, from $18\%$ below 16K to $42\%$ at 16K--32K and $65\%$ at 32K--40K.

\paragraph{Concurrent serving.}
\Cref{fig:scaling}b reports steady-state throughput on MATH-500 as concurrency grows from 1 to 8.
Batching amplifies the overhead of unified verification, and DominoTree and DDTree fall to about AR throughput at $C{=}8$.
From $C{=}1$ to $8$, DominoTree and \method{} both keep $\tau$ nearly constant, yet DominoTree's throughput grows only $3.2\times$ against $4.5\times$ for \method{}, so the gap comes from round time.
\method{} leads at every concurrency across its tree budgets: the default 32-node tree leads at $C{=}1$--$2$ and matches the 16-node tree at $C{=}4$, while at $C{=}8$ (where verification becomes compute-bound) switching to 16 nodes reaches 3,094\,tok/s ($10\%$ above DSpark and $2.4\times$ DominoTree).

\subsection{Thinking vs.\ Non-Thinking Mode}
\label{sec:mode-transfer}

\begin{table}[!ht]
\caption{Thinking and non-thinking drafts evaluated in both inference modes on Qwen3-4B MATH-500. Cells report speedup over AR in each mode, $\tau$, and solved problems out of 500.}
\label{tab:modes}
\centering
\fontsize{7.8}{9.4}\selectfont
\setlength{\tabcolsep}{4pt}
\renewcommand{\arraystretch}{1.10}
\begin{tabularx}{\columnwidth}{@{}Lcc@{}}
\toprule
Inference mode & Thinking draft & Non-thinking draft \\
\midrule
Thinking & \textbf{2.89$\times$} (\textbf{6.41}, 478) & 2.39$\times$ (5.30, 475) \\
Non-thinking & 3.77$\times$ (8.31, 399) & \textbf{3.92$\times$} (\textbf{8.67}, 403) \\
\bottomrule
\end{tabularx}
\end{table}

Non-thinking responses are much shorter, narrowing the long-output regime where \method{} gains most.
With a draft trained on non-thinking trajectories, \method{} still matches or exceeds all baselines on 11 of 12 benchmarks for Qwen3-4B, though its geometric-mean margin over DominoTree narrows from $28\%$ in thinking mode to $11\%$.
\Cref{tab:modes} swaps the two drafts across modes on MATH-500.
Transfer is asymmetric: in non-thinking mode, the thinking draft retains $96\%$ of the dedicated draft's speedup, whereas in thinking mode, the non-thinking draft loses $17\%$.
Thinking trajectories cover short-response patterns (but not vice versa), so one thinking draft serves mixed traffic.

\section{Related Work}
\label{sec:related}

\paragraph{Draft distillation and feature-conditioned speculation.}
DistillSpec \citep{zhou2024distillspec} distills standalone drafters from soft target logits, on-policy distillation \citep{agarwal2024onpolicy,gu2024minillm} trains on model-generated rollouts to reduce exposure bias, and online speculative decoding \citep{liu2024online} adapts drafters to live traffic.
Feature-conditioned methods attach lightweight draft layers to target states: EAGLE/EAGLE-2/EAGLE-3 \citep{li2024eagle,li2024eagle2,eagle3} predict next-step or multi-layer features, HASS \citep{zhang2025hass} aligns training and inference draft states, and GliDe \citep{du2024glide} reuses target KV caches.
\method{} brings full-trajectory soft distillation to parallel draft trees and supervises both of their heads.

\paragraph{Tree-based and parallel drafting.}
SpecInfer \citep{miao2024specinfer} and Medusa \citep{cai2024medusa} verify branching candidate trees in parallel via tree attention masks; Hydra \citep{ankner2024hydra} adds sequential dependence across draft heads; and Sequoia \citep{chen2024sequoia} and OPT-Tree \citep{wang2024opttree} optimize tree topology under hardware budgets.
Recently, block-diffusion and parallel block drafters---DFlash \citep{dflash}, Domino \citep{domino}, DominoTree \citep{dominotree}, DDTree \citep{ddtree}, and confidence-scheduled DSpark \citep{dspark}---predict multi-token blocks in one pass and optionally expand them into draft trees.
\method{} builds on DominoTree's dual-head tree parameterization and addresses both its pruning loss over long trajectories and its verification slowdown on long contexts.

\paragraph{Shared-prefix and long-context attention.}
Paged KV management \citep{kwon2023vllm,sglang} and associative online-softmax LSE merging \citep{dao2022flashattention,dao2024flashattention2} enable prefix-sharing kernels such as Hydragen \citep{juravsky2024hydragen}, DeFT \citep{yao2025deft}, and FlashInfer \citep{ye2025flashinfer}.
For long-context speculative decoding, TriForce \citep{sun2024triforce} and MagicDec \citep{sadhukhan2025magicdec} use sparse or hierarchical draft KV caches, while LongSpec \citep{yang2025longspec} pairs windowed drafting with LSE-merged hybrid tree attention.
Building on this split, \method{} enables paged, CUDA-graphed concurrent verification via reusable suffix plans.

\section{Conclusion}
\label{sec:conclusion}

Tree-based speculative decoding loses much of its advantage in long-horizon serving for two reasons: draft probabilities drift over long trajectories, so finite-budget pruning discards likely continuations, and unified masked verification makes round latency grow with context length and concurrency.
\method{} addresses the first by distilling both draft-tree heads with soft targets over complete trajectories, and the second by splitting tree attention into an unmasked prefix pass and a fixed-shape masked suffix pass.
In thinking mode across Qwen3-4B, 8B, and 14B, \method{} attains the highest accepted length on every benchmark and up to $4.19\times$ speedup over AR, and it remains nearly $2\times$ faster than AR on 32K--40K-token agent contexts, where several baselines fall below AR.
Our evaluation covers single-GPU dense models; extending \method{} to MoE targets and tensor-parallel serving is left to future work.

\ificmlshowauthors
\section*{Acknowledgments}
This work was supported by the Zhongguancun Academy (Grant No.~C20250501).
This work was also supported in part by the Shaanxi Key Technology R\&D Program under Grant 2024GX-ZDCYL-02-15, in part by the Natural Science Funds for Distinguished Young Scholar of Shaanxi under Grant 2025JC-JCQN-079.
This work was also supported by the National Key Laboratory of Advanced Communication Networks (Grant No.~HHX26641X006).
\fi

\section*{AI Disclosure Statement}
We used generative AI tools to assist with implementing and debugging experimental and plotting code, literature exploration, and drafting and editing portions of the manuscript.
All research directions, experimental designs, and conclusions were determined by the authors.
All AI-assisted outputs were independently reviewed and verified by the authors---including all code, mathematical claims, experimental results, and citations---who take full responsibility for the content of the paper.

\section*{Impact Statement}
This paper presents work whose goal is to advance the inference efficiency of large language models via distribution-preserving speculative decoding.
Lowering per-token latency and compute overhead can reduce the energy and hardware footprint of long-horizon LLM serving without altering underlying model capabilities or safety properties.

\bibliography{references}
\bibliographystyle{icml2027}

\newpage
\appendix
\onecolumn
\raggedbottom
\section{Experimental Configuration}
\label{sec:app-config}

\paragraph{Runtime and baseline setup.}
All evaluations run in BF16 on $1\times$ NVIDIA H100 80\,GB using SGLang revision \texttt{c757c4bb7c55} and DominoTree revision \texttt{6f5a2bfec7bb}.
Official baseline checkpoints are evaluated under common sampling settings (temperature $1.0$, top-$p{=}1.0$, no top-$k$ filtering, seed 42, 40,960-token context window with 128 tokens reserved when computing the output cap).
For Qwen3-4B and Qwen3-8B, DFlash, Domino, DominoTree, and \method{} use block width $B{=}16$, with a 32-node candidate tree ($N{=}33$ verification slots including the committed root) for DominoTree and \method{}.
EAGLE-3 uses 3 drafting steps, top-$k{=}4$, and 16 verification slots; DSpark uses 7 draft positions and 8 verification slots.
For Qwen3-14B, DFlash uses 7 draft positions with the DeepSpec block executor; DDTree constructs 32-node trees from the DFlash draft (width 16 for 4B/8B, width 7 for 14B) verified by SGLang tree verification.
Correctness is scored on the final answer extracted after the thinking trace; \method{} disables split-KV for the short suffix pass.

\paragraph{Training recipe.}
Training prompts are drawn from Puzzle-KD-Nemotron-Post-Training-Dataset-v2, CodeAlpaca, ShareGPT, and UltraChat \citep{ding2023ultrachat} with benchmark overlap filtering; each target generates trajectories until \texttt{EOS} or the context limit (\cref{tab:training}).
Each optimizer step accumulates 8 trajectories with up to 256 uniform anchors each.
Teacher context features and top-128 probabilities are computed on-the-fly with bounded buffering and renormalized over the top-128 support.
We train with fixed base auxiliary weight $\lambda{=}0.25$, depth decay $\gamma{=}0.95$, learning rate $4\times 10^{-5}$, and $4\%$ linear warmup for up to 6 epochs, validating every 250 steps on up to 64 anchors per trajectory with the 32-node tree builder and early-stopping after 6 non-improving checks past epoch 1.
The drafter is initialized from Domino on Qwen3-4B/8B and, on Qwen3-14B, from DFlash with an added GRU head whose final residual projection is zero-initialized.

\paragraph{Pruning analysis and exactness test.}
We sample 8 anchors from each of 128 validation Qwen3-4B thinking trajectories (1,024 roots).
Token pruning is evaluated at positions 2--16 with a top-64 shortlist under the base head; tree pruning expands 8 children per parent with beam width 32 (256-node pool) and retains 32 nodes.
Ground-truth target probabilities come from causal forwards along reference continuations (token pruning) and tree-masked forwards over the 256-node pool (tree pruning).
For verification equivalence, we compare \method{}'s decomposed attention (\cref{eq:decomp-attn,eq:lse-merge}) against unified masked tree attention across 40 randomized dynamic-shape and 40 CUDA-graph cases spanning irregular tree masks and heterogeneous prefix lengths; outputs are bitwise identical in all 40/40 cases in both modes.

\begin{table}[H]
\caption{Training corpora, selected checkpoints, and validation 32-node reference path advance.}
\label{tab:training}
\centering
\fontsize{7.5}{8.8}\selectfont
\setlength{\tabcolsep}{5.5pt}
\renewcommand{\arraystretch}{1.03}
\begin{tabular}{llrrccr}
\toprule
Target model & Mode & Train trajectories & Val.\ trajectories & Block / Tree budget & Selected step & Val.\ 32-node advance \\
\midrule
Qwen3-4B & Thinking & 49,960 & 1,995 & 16 / 32 nodes & 31,250 & 6.012 \\
Qwen3-4B & Non-thinking & 49,833 & 1,995 & 16 / 32 nodes & 18,500 & 7.604 \\
Qwen3-8B & Thinking & 49,950 & 1,998 & 16 / 32 nodes & 35,250 & 6.084 \\
Qwen3-14B & Thinking & 49,965 & 1,999 & 16 / 32 nodes & 31,000 & 5.988 \\
\bottomrule
\end{tabular}
\end{table}

\section{Complete Benchmark Results}
\label{sec:app-results}

\subsection{Non-Thinking Evaluation}
\Cref{tab:main-nonthinking} reports the complete 12-column Qwen3-4B non-thinking evaluation at temperature $1.0$.

\begin{table}[H]
\caption{Decoding speedup over AR and accepted length $\tau$ for Qwen3-4B in non-thinking mode ($T=1.0$). AR reports decode throughput (tok/s); bold marks the best value per column.}
\label{tab:main-nonthinking}
\centering
\fontsize{6.65}{7.85}\selectfont
\setlength{\tabcolsep}{0.75pt}
\renewcommand{\arraystretch}{1.03}
\begin{tabularx}{\textwidth}{@{}l*{10}{ST}>{\hspace{3.5pt}}rrST@{}}
\toprule
\multirow{3}{*}[-4.5pt]{Method} & \multicolumn{2}{c}{\multirow{2}{*}[-2pt]{\hspace{3pt}MATH-500}} & \multicolumn{2}{c}{\multirow{2}{*}[-2pt]{\hspace{3pt}AIME 24}} & \multicolumn{2}{c}{\multirow{2}{*}[-2pt]{\hspace{3pt}AIME 25}} & \multicolumn{2}{c}{\multirow{2}{*}[-2pt]{\hspace{3pt}GPQA}} & \multicolumn{2}{c}{\multirow{2}{*}[-2pt]{\hspace{3pt}LCB}} & \multicolumn{2}{c}{\multirow{2}{*}[-2pt]{\hspace{3pt}SWE}} & \multicolumn{12}{c}{\hspace{3pt}Spec-Bench} \\
\cmidrule(l{4.5pt}r{0pt}){14-25}
 & \multicolumn{2}{c}{} & \multicolumn{2}{c}{} & \multicolumn{2}{c}{} & \multicolumn{2}{c}{} & \multicolumn{2}{c}{} & \multicolumn{2}{c}{} & \multicolumn{2}{c}{\hspace{3pt}MT-B.} & \multicolumn{2}{c}{\hspace{3pt}Trans.} & \multicolumn{2}{c}{\hspace{3pt}Sum.} & \multicolumn{2}{c}{\hspace{3pt}QA} & \multicolumn{2}{c}{\hspace{3pt}Math} & \multicolumn{2}{c}{\hspace{3pt}RAG} \\
\cmidrule(l{4.5pt}r{0.5pt}){2-3}\cmidrule(l{4.5pt}r{0.5pt}){4-5}\cmidrule(l{4.5pt}r{0.5pt}){6-7}\cmidrule(l{4.5pt}r{0.5pt}){8-9}\cmidrule(l{4.5pt}r{0.5pt}){10-11}\cmidrule(l{4.5pt}r{0.5pt}){12-13}\cmidrule(l{4.5pt}r{0.5pt}){14-15}\cmidrule(l{4.5pt}r{0.5pt}){16-17}\cmidrule(l{4.5pt}r{0.5pt}){18-19}\cmidrule(l{4.5pt}r{0.5pt}){20-21}\cmidrule(l{4.5pt}r{0.5pt}){22-23}\cmidrule(l{4.5pt}){24-25}
 & Spd. & $\tau$ & Spd. & $\tau$ & Spd. & $\tau$ & Spd. & $\tau$ & Spd. & $\tau$ & Spd. & $\tau$ & Spd. & $\tau$ & Spd. & $\tau$ & Spd. & $\tau$ & Spd. & $\tau$ & Spd. & $\tau$ & Spd. & $\tau$ \\
\midrule
\multicolumn{25}{@{}c@{}}{\textbf{Qwen3-4B (Non-thinking)}} \\
\midrule
AR & \multicolumn{2}{c}{\hspace{3pt}232.0} & \multicolumn{2}{c}{\hspace{3pt}226.0} & \multicolumn{2}{c}{\hspace{3pt}225.8} & \multicolumn{2}{c}{\hspace{3pt}230.0} & \multicolumn{2}{c}{\hspace{3pt}228.0} & \multicolumn{2}{c}{\hspace{3pt}185.4} & \multicolumn{2}{c}{\hspace{3pt}222.1} & \multicolumn{2}{c}{\hspace{3pt}236.8} & \multicolumn{2}{c}{\hspace{3pt}230.2} & \multicolumn{2}{c}{\hspace{3pt}233.0} & \multicolumn{2}{c}{\hspace{3pt}232.8} & \multicolumn{2}{c}{\hspace{3pt}229.7} \\
EAGLE-3 & 1.69$\times$ & 2.92 & 1.68$\times$ & 2.85 & 1.67$\times$ & 2.80 & 1.59$\times$ & 2.68 & 1.60$\times$ & 2.71 & 1.43$\times$ & 2.54 & 1.65$\times$ & 2.75 & 1.27$\times$ & 2.25 & 1.49$\times$ & 2.54 & 1.50$\times$ & 2.54 & 1.81$\times$ & 3.09 & 1.55$\times$ & 2.73 \\
DFlash & \textbf{3.92}$\times$ & 6.10 & 3.03$\times$ & 4.71 & 3.10$\times$ & 4.81 & 2.44$\times$ & 3.79 & 3.11$\times$ & 5.00 & 1.81$\times$ & 2.71 & 2.06$\times$ & 3.09 & \textbf{1.62}$\times$ & 2.67 & 1.65$\times$ & 2.57 & 1.64$\times$ & 2.54 & 3.53$\times$ & 5.53 & 1.86$\times$ & 2.89 \\
Domino & 3.29$\times$ & 6.10 & 2.44$\times$ & 4.71 & 2.34$\times$ & 4.52 & 1.97$\times$ & 3.78 & 2.92$\times$ & 5.62 & 2.22$\times$ & 3.76 & 1.95$\times$ & 3.49 & 1.34$\times$ & 2.97 & 1.61$\times$ & 2.93 & 1.57$\times$ & 3.03 & 4.36$\times$ & 8.33 & 1.85$\times$ & 3.28 \\
DominoTree & 3.67$\times$ & 8.02 & 2.74$\times$ & 6.15 & 2.83$\times$ & 6.32 & 2.30$\times$ & 5.13 & 2.99$\times$ & 6.87 & 1.78$\times$ & 5.01 & 2.29$\times$ & 4.92 & 1.56$\times$ & 3.97 & 1.86$\times$ & 4.17 & 1.94$\times$ & \textbf{4.30} & 4.48$\times$ & 9.96 & 2.08$\times$ & 4.63 \\
DDTree & 3.37$\times$ & 7.73 & 2.68$\times$ & 6.18 & 2.62$\times$ & 6.09 & 2.29$\times$ & 5.22 & 2.66$\times$ & 6.70 & 1.29$\times$ & 3.71 & 1.92$\times$ & 4.23 & 1.35$\times$ & 3.53 & 1.54$\times$ & 3.54 & 1.54$\times$ & 3.50 & 3.18$\times$ & 7.26 & 1.76$\times$ & 4.01 \\
DSpark & 3.54$\times$ & 5.75 & 2.56$\times$ & 4.96 & 3.13$\times$ & 5.15 & 2.02$\times$ & 4.05 & 1.69$\times$ & 5.12 & 1.73$\times$ & 3.60 & 1.70$\times$ & 3.71 & 1.48$\times$ & 3.11 & 1.22$\times$ & 3.08 & 1.01$\times$ & 3.28 & 1.64$\times$ & 6.30 & 1.13$\times$ & 3.52 \\
\rowcolor{ocyroerow}
\method{} & \textbf{3.92}$\times$ & \textbf{8.67} & \textbf{3.20}$\times$ & \textbf{6.82} & \textbf{3.21}$\times$ & \textbf{6.84} & \textbf{2.52}$\times$ & \textbf{5.63} & \textbf{3.28}$\times$ & \textbf{7.06} & \textbf{2.74}$\times$ & \textbf{5.89} & \textbf{2.40}$\times$ & \textbf{4.97} & 1.56$\times$ & \textbf{4.04} & \textbf{1.96}$\times$ & \textbf{4.29} & \textbf{1.96}$\times$ & 4.24 & \textbf{5.08}$\times$ & \textbf{11.09} & \textbf{2.21}$\times$ & \textbf{4.75} \\
\bottomrule
\end{tabularx}
\end{table}

\clearpage
\subsection{Absolute Decoding Speeds}
\Cref{tab:absolute-speed} reports absolute decode throughputs (tokens/s) corresponding to the relative speedups in \cref{tab:main} across all three target sizes.

\begin{table}[H]
\caption{Absolute decode throughput (tok/s) in thinking mode ($T=1.0$) corresponding to \cref{tab:main}; bold marks the best value per column. GPQA: GPQA-Diamond; LCB: LiveCodeBench-v6; SWE: SWE-bench Verified.}
\label{tab:absolute-speed}
\centering
\fontsize{7.6}{8.8}\selectfont
\setlength{\tabcolsep}{2pt}
\renewcommand{\arraystretch}{1.04}
\begin{tabularx}{\textwidth}{@{}l>{\hsize=1.22\hsize\raggedleft\arraybackslash}X*{11}{>{\hsize=0.98\hsize\raggedleft\arraybackslash}X}@{}}
\toprule
\multirow{2}{*}[-2pt]{Method} & \multirow{2}{*}[-2pt]{MATH-500} & \multirow{2}{*}[-2pt]{AIME 24} & \multirow{2}{*}[-2pt]{AIME 25} & \multirow{2}{*}[-2pt]{GPQA} & \multirow{2}{*}[-2pt]{LCB} & \multirow{2}{*}[-2pt]{SWE} & \multicolumn{6}{c}{Spec-Bench} \\
\cmidrule(l{4pt}r{0pt}){8-13}
 & & & & & & & MT-B. & Trans. & Sum. & QA & Math & RAG \\
\midrule
\multicolumn{13}{@{}c@{}}{\textbf{Qwen3-4B}} \\
\midrule
AR & 222.6 & 208.2 & 204.1 & 219.8 & 212.4 & 199.5 & 229.6 & 235.4 & 233.2 & 234.3 & 231.5 & 232.2 \\
EAGLE-3 & 349.3 & 322.6 & 317.0 & 332.3 & 326.9 & 284.3 & 357.6 & 325.6 & 328.6 & 348.2 & 373.9 & 358.1 \\
DFlash & 456.2 & 364.8 & 329.1 & 366.1 & 333.8 & 278.1 & 413.4 & 430.3 & 338.3 & 363.2 & 464.8 & 398.1 \\
Domino & 425.2 & 366.3 & 344.0 & 337.7 & 360.9 & 331.1 & 392.1 & 398.2 & 326.9 & 350.6 & 469.0 & 392.6 \\
DominoTree & 465.2 & 346.7 & 343.3 & 375.3 & 354.6 & 288.8 & 447.5 & 448.1 & 378.1 & 412.8 & 511.0 & 451.4 \\
DDTree & 403.8 & 285.4 & 263.8 & 331.9 & 289.5 & 212.1 & 389.3 & 411.8 & 329.3 & 349.4 & 430.0 & 381.7 \\
DSpark & 540.1 & 466.1 & 466.3 & 458.0 & 451.1 & 257.4 & 483.6 & 475.0 & 400.2 & \textbf{532.0} & 555.0 & \textbf{487.4} \\
\rowcolor{ocyroerow}
\method{} & \textbf{644.3} & \textbf{564.4} & \textbf{560.6} & \textbf{460.3} & \textbf{536.3} & \textbf{435.3} & \textbf{500.1} & \textbf{505.0} & \textbf{411.5} & 439.7 & \textbf{622.8} & 484.2 \\
\midrule
\multicolumn{13}{@{}c@{}}{\textbf{Qwen3-8B}} \\
\midrule
AR & 146.4 & 113.4 & 117.4 & 141.5 & 142.6 & 137.0 & 150.3 & 152.6 & 151.7 & 151.6 & 150.7 & 151.4 \\
EAGLE-3 & 259.1 & 243.7 & 243.1 & 249.7 & 251.2 & 227.1 & 260.5 & 242.6 & 243.2 & 246.3 & 275.9 & 265.4 \\
DFlash & 320.4 & 246.5 & 231.7 & 255.1 & 223.1 & 201.0 & 280.4 & 290.1 & 235.0 & 249.1 & 327.7 & 269.7 \\
Domino & 286.6 & 286.4 & 292.4 & 266.1 & 264.4 & 244.9 & 280.5 & 288.3 & 244.9 & 249.7 & 341.6 & 284.9 \\
DominoTree & 370.1 & 314.3 & 291.0 & 306.1 & 285.0 & 240.7 & 336.3 & 343.7 & 294.3 & 305.2 & 397.1 & 344.0 \\
DDTree & 293.1 & 239.7 & 217.9 & 257.4 & 219.0 & 181.3 & 301.7 & 315.1 & 260.7 & 268.1 & 353.6 & 298.4 \\
DSpark & 398.4 & 337.7 & 353.0 & 341.1 & 339.7 & 292.2 & 349.6 & 336.5 & 294.6 & 320.2 & 403.2 & 347.6 \\
\rowcolor{ocyroerow}
\method{} & \textbf{524.0} & \textbf{475.0} & \textbf{464.9} & \textbf{392.7} & \textbf{423.0} & \textbf{360.8} & \textbf{402.3} & \textbf{417.2} & \textbf{343.3} & \textbf{348.8} & \textbf{502.6} & \textbf{389.7} \\
\midrule
\multicolumn{13}{@{}c@{}}{\textbf{Qwen3-14B}} \\
\midrule
AR & 87.7 & 85.1 & 84.5 & 87.5 & 85.8 & 85.2 & 88.4 & 86.5 & 89.1 & 89.7 & 89.4 & 88.8 \\
EAGLE-3 & 168.7 & 157.6 & 156.2 & 152.4 & 153.0 & 144.2 & 155.2 & 147.3 & 133.4 & 141.8 & 169.6 & 145.3 \\
DFlash & 224.5 & 209.7 & 212.3 & 178.8 & 186.9 & 182.4 & 187.3 & 191.2 & 165.5 & 170.4 & 221.5 & 185.3 \\
DDTree & 238.4 & 209.7 & 208.2 & 199.0 & 198.2 & 184.3 & 214.7 & 218.6 & 191.0 & 197.8 & 242.3 & 211.8 \\
DSpark & 258.9 & 243.8 & 244.0 & 216.1 & 225.7 & 206.0 & 224.9 & 222.1 & 196.5 & 206.7 & 264.1 & 225.1 \\
\rowcolor{ocyroerow}
\method{} & \textbf{361.5} & \textbf{324.3} & \textbf{331.9} & \textbf{254.5} & \textbf{295.1} & \textbf{255.6} & \textbf{272.6} & \textbf{281.0} & \textbf{229.2} & \textbf{239.8} & \textbf{340.0} & \textbf{258.8} \\
\bottomrule
\end{tabularx}
\end{table}

\subsection{Task Correctness and Request Latency}
\Cref{tab:quality} reports solved-problem counts across all five scored reasoning and coding benchmarks, confirming distribution-preserving speculative verification.
\Cref{tab:latency} summarizes mean TTFT, mean request end-to-end latency, accepted length $\tau$, and repetition/truncation counts on MATH-500.

\begin{table}[H]
\caption{Task correctness (number of solved problems with one sampled completion per prompt, $T=1.0$). All speculative methods are distribution-preserving; small differences reflect sampling variance.}
\label{tab:quality}
\centering
\fontsize{7.4}{8.5}\selectfont
\setlength{\tabcolsep}{7.5pt}
\renewcommand{\arraystretch}{1.02}
\begin{tabular}{lll*{5}{r}}
\toprule
Target & Mode & Method & MATH-500 (/500) & AIME 24 (/30) & AIME 25 (/30) & GPQA (/198) & LCB (/1055) \\
\midrule
Qwen3-4B & Thinking & AR & 479 & 21 & 21 & 99 & 749 \\
 &  & EAGLE-3 & 477 & 20 & 19 & 107 & 761 \\
 &  & DFlash & 475 & 22 & 22 & 108 & 761 \\
 &  & Domino & 476 & 23 & 19 & 106 & 755 \\
 &  & DominoTree & 475 & 23 & 21 & 101 & 750 \\
 &  & DDTree & 471 & 23 & 19 & 112 & 754 \\
 &  & DSpark & 478 & 20 & 22 & 106 & 766 \\
\rowcolor{ocyroerow}
 &  & \method{} & 478 & 22 & 22 & 100 & 757 \\
\midrule
Qwen3-8B & Thinking & AR & 483 & 24 & 22 & 116 & 779 \\
 &  & EAGLE-3 & 488 & 24 & 23 & 122 & 772 \\
 &  & DFlash & 484 & 23 & 22 & 115 & 772 \\
 &  & Domino & 483 & 23 & 20 & 119 & 776 \\
 &  & DominoTree & 491 & 25 & 19 & 116 & 782 \\
 &  & DDTree & 489 & 24 & 21 & 117 & 778 \\
 &  & DSpark & 488 & 21 & 21 & 123 & 779 \\
\rowcolor{ocyroerow}
 &  & \method{} & 482 & 21 & 21 & 123 & 787 \\
\midrule
Qwen3-14B & Thinking & AR & 488 & 24 & 24 & 119 & 813 \\
 &  & EAGLE-3 & 486 & 20 & 21 & 127 & 816 \\
 &  & DFlash & 485 & 24 & 19 & 121 & 809 \\
 &  & DDTree & 485 & 22 & 24 & 121 & 812 \\
 &  & DSpark & 487 & 25 & 23 & 122 & 819 \\
\rowcolor{ocyroerow}
 &  & \method{} & 488 & 25 & 24 & 120 & 813 \\
\midrule
Qwen3-4B & Non-thinking & AR & 408 & 8 & 5 & 76 & 392 \\
 &  & EAGLE-3 & 397 & 7 & 5 & 79 & 389 \\
 &  & DFlash & 395 & 9 & 5 & 83 & 379 \\
 &  & Domino & 404 & 6 & 6 & 92 & 387 \\
 &  & DominoTree & 406 & 6 & 6 & 91 & 397 \\
 &  & DDTree & 400 & 5 & 6 & 78 & 382 \\
 &  & DSpark & 405 & 8 & 6 & 91 & 398 \\
\rowcolor{ocyroerow}
 &  & \method{} & 403 & 6 & 4 & 86 & 385 \\
\bottomrule
\end{tabular}
\end{table}

\begin{table}[H]
\caption{Mean time-to-first-token (TTFT), request end-to-end latency (E2E), accepted length $\tau$, and output usability (repetitions and truncations across all 500 prompts) on MATH-500 in thinking mode ($T=1.0$).}
\label{tab:latency}
\centering
\fontsize{7.4}{8.5}\selectfont
\setlength{\tabcolsep}{8pt}
\renewcommand{\arraystretch}{1.02}
\begin{tabular}{ll*{5}{r}}
\toprule
Target & Method & TTFT (ms) & Mean E2E (s) & Accepted length $\tau$ & Repeated & Truncated \\
\midrule
Qwen3-4B & AR & 14.07 & 18.59 & 1.00 & 0 & 0 \\
 & EAGLE-3 & 22.50 & 11.99 & 2.71 & 0 & 0 \\
 & DFlash & 18.71 & 8.95 & 3.21 & 0 & 0 \\
 & Domino & 12.16 & 9.69 & 3.52 & 0 & 0 \\
 & DominoTree & 14.47 & 8.82 & 4.94 & 0 & 0 \\
 & DDTree & 13.64 & 10.06 & 4.44 & 0 & 0 \\
 & DSpark & 17.88 & 7.78 & 3.88 & 0 & 0 \\
\rowcolor{ocyroerow}
 & \method{} & 16.61 & \textbf{6.58} & \textbf{6.41} & 0 & 0 \\
\midrule
Qwen3-8B & AR & 13.99 & 32.54 & 1.00 & 0 & 0 \\
 & EAGLE-3 & 22.53 & 18.01 & 2.68 & 0 & 0 \\
 & DFlash & 18.60 & 14.86 & 3.16 & 0 & 0 \\
 & Domino & 16.51 & 16.80 & 3.62 & 0 & 0 \\
 & DominoTree & 15.47 & 12.50 & 5.00 & 0 & 0 \\
 & DDTree & 18.78 & 15.67 & 4.46 & 0 & 0 \\
 & DSpark & 19.07 & 11.91 & 3.94 & 0 & 0 \\
\rowcolor{ocyroerow}
 & \method{} & 14.80 & \textbf{8.98} & \textbf{6.46} & 0 & 0 \\
\midrule
Qwen3-14B & AR & 22.28 & 45.95 & 1.00 & 0 & 1 \\
 & EAGLE-3 & 35.21 & 22.90 & 2.64 & 0 & 0 \\
 & DFlash & 23.60 & 17.18 & 3.31 & 0 & 0 \\
 & DDTree & 19.02 & 16.06 & 4.35 & 0 & 0 \\
 & DSpark & 29.55 & 15.23 & 3.96 & 0 & 0 \\
\rowcolor{ocyroerow}
 & \method{} & 22.13 & \textbf{11.22} & \textbf{6.48} & 0 & 1 \\
\bottomrule
\end{tabular}
\end{table}

\clearpage
\subsection{Long-Context SWE-bench and Steady-State Concurrency Details}
\label{sec:app-swe}
\Cref{tab:swe} details SWE-bench Verified replay performance across the three input-context buckets (29,319 total requests, with prefix caching enabled within each episode and cleared between episodes).
Holding the \method{} 4B draft fixed across 1,089 SWE-bench calls spanning the three buckets, decomposed verification raises throughput from $403.1 \to 474.2\text{\,tok/s}$ ($+17.6\%$, under $16\text{K}$), $254.9 \to 362.7\text{\,tok/s}$ ($+42.3\%$, $16\text{K}$--$32\text{K}$), and $200.0 \to 330.8\text{\,tok/s}$ ($+65.4\%$, $21.47 \to 13.44\text{\,ms/round}$ at $32\text{K}$--$40\text{K}$).
\Cref{tab:concurrency-steady} reports closed-loop concurrent serving: each cell keeps $C$ requests in flight, refilling from the MATH-500 prompts as requests finish, and counts tokens generated in a 300-second window after a 20-second warmup. The server admits up to 16 running requests, so no request ever waits in its queue; we verify this from the scheduler logs.

\begin{table}[H]
\caption{SWE-bench replay decode throughput (tok/s), accepted length $\tau$, and mean speculative round time (ms) grouped by input context length on Qwen3-4B (thinking, $T=1.0$). Prefix cache is enabled within each episode history and cleared between episodes.}
\label{tab:swe}
\centering
\footnotesize
\setlength{\tabcolsep}{6pt}
\renewcommand{\arraystretch}{1.06}
\begin{tabular}{lrrr@{\hspace{14pt}}rrr@{\hspace{14pt}}rrr}
\toprule
Method & \multicolumn{3}{c}{$<16$K (18,013 reqs)} & \multicolumn{3}{c}{16K--32K (9,232 reqs)} & \multicolumn{3}{c}{32K--40K (2,074 reqs)} \\
\cmidrule(l{4pt}r{12pt}){2-4}\cmidrule(l{4pt}r{12pt}){5-7}\cmidrule(l{4pt}r{4pt}){8-10}
 & Tok/s & $\tau$ & ms/rd & Tok/s & $\tau$ & ms/rd & Tok/s & $\tau$ & ms/rd \\
\midrule
AR & 207.6 & 1.00 & 4.82 & 182.8 & 1.00 & 5.47 & 164.4 & 1.00 & 6.08 \\
EAGLE-3 & 301.4 & 2.64 & 8.75 & 252.0 & 2.56 & 10.17 & 218.6 & 2.54 & 11.62 \\
DFlash & 318.5 & 2.33 & 7.29 & 213.0 & 1.72 & 8.08 & 173.6 & 1.52 & 8.77 \\
Domino & 366.2 & 3.04 & 8.30 & 270.5 & 2.47 & 9.12 & 217.4 & 2.14 & 9.82 \\
DominoTree & 350.0 & 4.32 & 12.33 & 209.1 & 3.58 & 17.11 & 143.8 & 3.09 & 21.48 \\
DDTree & 267.0 & 3.36 & 12.58 & 143.5 & 2.48 & 17.25 & 100.8 & 2.18 & 21.56 \\
DSpark & 283.1 & 3.21 & 11.34 & 216.9 & 2.63 & 12.13 & 160.3 & 2.28 & 14.19 \\
\rowcolor{ocyroerow}
\method{} & \textbf{467.3} & \textbf{5.01} & 10.70 & \textbf{375.0} & \textbf{4.59} & 12.22 & \textbf{323.7} & \textbf{4.43} & 13.66 \\
\bottomrule
\end{tabular}
\end{table}

\begin{table}[H]
\caption{Steady-state system throughput (tok/s) and accepted length $\tau$ under closed-loop concurrent serving on MATH-500 (Qwen3-4B, thinking, $T=1.0$). Each cell keeps $C$ requests in flight for a 300-second window after a 20-second warmup; the server never queues requests. Both \method{} rows use one draft checkpoint with different tree budgets.}
\label{tab:concurrency-steady}
\centering
\footnotesize
\setlength{\tabcolsep}{6.5pt}
\renewcommand{\arraystretch}{1.06}
\begin{tabular}{lrrrr@{\hspace{16pt}}rrrr}
\toprule
Method & \multicolumn{4}{c}{Steady-state throughput (tok/s)} & \multicolumn{4}{c}{Accepted length $\tau$} \\
\cmidrule(l{4pt}r{14pt}){2-5}\cmidrule(l{4pt}r{4pt}){6-9}
 & $C=1$ & $C=2$ & $C=4$ & $C=8$ & $C=1$ & $C=2$ & $C=4$ & $C=8$ \\
\midrule
AR & 218 & 393 & 737 & 1,220 & 1.00 & 1.00 & 1.00 & 1.00 \\
EAGLE-3 & 344 & 585 & 1,045 & 1,529 & 2.72 & 2.71 & 2.71 & 2.71 \\
DFlash & 404 & 760 & 1,481 & 2,401 & 2.98 & 3.08 & 3.20 & 3.16 \\
Domino & 391 & 695 & 1,363 & 2,268 & 3.31 & 3.34 & 3.51 & 3.48 \\
DSpark & 530 & 1,009 & 1,810 & 2,809 & 3.77 & 3.85 & 3.85 & 3.81 \\
DominoTree & 399 & 760 & 1,154 & 1,280 & 4.63 & 4.92 & 4.92 & 4.94 \\
DDTree & 349 & 574 & 922 & 1,174 & 4.10 & 4.16 & 4.42 & 4.53 \\
\rowcolor{ocyroerow}
\method{} (32-node tree) & \textbf{625} & \textbf{1,134} & 1,984 & 2,782 & 6.24 & 6.29 & 6.27 & 6.36 \\
\rowcolor{ocyroerow}
\method{} (16-node tree) & 571 & 1,127 & \textbf{1,987} & \textbf{3,094} & 5.41 & 5.68 & 5.57 & 5.61 \\
\bottomrule
\end{tabular}
\end{table}

\end{document}